\documentclass{article}

\PassOptionsToPackage{numbers}{natbib}

\usepackage[preprint]{neurips_2026}

\usepackage[utf8]{inputenc}
\usepackage[T1]{fontenc}
\usepackage{hyperref}
\usepackage{url}
\usepackage{booktabs}
\usepackage{amsfonts}
\usepackage{amsmath}
\usepackage{amssymb}
\usepackage{nicefrac}
\usepackage{microtype}
\usepackage{xcolor}
\usepackage{graphicx}
\usepackage{algorithm}
\usepackage{algorithmic}
\usepackage{multirow}
\usepackage{subcaption}
\usepackage{enumitem}

\newcommand{\crisp}{\textsc{Crisp}}
\newcommand{\cemb}{C_{\text{emb}}}
\newcommand{\hsem}{H_{\text{sem}}}

\title{CRISP: Coarse-to-Fine Refinement with Informative Global Semantic Profiling for Topic Dilution}

\author{%
  Yuanfeng Shang$^{1,*}$ \quad Yishan Jiang$^{2,*}$ \quad Jiaren Li$^{3}$ \\
  Xiaorui Wang$^{4}$ \quad Yuxuan Yang$^{4}$ \quad Chunjie Luo$^{1}$ \\
  Fanda Fan$^{1,\dagger}$ \quad Jianfeng Zhan$^{1,4}$ \\[0.5em]
  {\normalfont $^{1}$Institute of Computing Technology, Chinese Academy of Sciences} \\
  {\normalfont $^{2}$Beijing University of Technology} \\
  {\normalfont $^{3}$Beijing Jiaotong University} \\
  {\normalfont $^{4}$University of Chinese Academy of Sciences} \\
  {\normalfont Beijing, China} \\
  {\normalfont\texttt{shangyuanfeng@ict.ac.cn}, \texttt{fanfanda@ict.ac.cn}} \\
  {\normalfont\small $^{*}$Equal contribution. $^{\dagger}$Corresponding author.}
}

\begin{document}

\maketitle

\begin{abstract}
  When large language models (LLMs) generate topic labels in standard pipelines, each label is produced in isolation from the rest of the document collection. We show that this lack of global context leads to \textbf{Topic Dilution}: labels that are semantically valid but systematically too broad to differentiate between clusters. We trace this failure to a dual deficiency---\textit{contextual isolation} deprives the LLM of cross-cluster awareness, while \textit{unfiltered intra-cluster noise} obscures each cluster's distinctive identity. We propose \crisp{}, a training-free coarse-to-fine framework that first constructs a discriminative profile of the entire document space and then uses this profile to steer fine-grained per-cluster label generation, supplying the cross-cluster awareness absent from standard pipelines. We further introduce Semantic Entropy ($\hsem$), a metric that captures over-generalization where conventional co-occurrence measures fail. On standard benchmarks, \crisp{} reduces semantic entropy to within $0.01$ entropy units of embedding-based discriminability on all three benchmarks and lifts label-driven document retrieval P@5 from 0.37 to 0.71. On 20\,Newsgroups, \crisp{}-All achieves a zero-shot classification Macro-F1 of 44.3\,\%, compared with 33.8\,\% for TopicGPT.
\end{abstract}

\section{Introduction}
\label{sec:introduction}

Topic modeling has shifted from \textit{extraction} to \textit{generation}~\citep{churchill2022evolution,abdelrazek2023topic}. Classical approaches, most notably LDA~\citep{blei2003latent} and embedding-based methods such as BERTopic~\citep{grootendorst2022bertopic} and Top2Vec~\citep{sia2020tired,angelov2020top2vec}, represent topics as distributions over a closed-set corpus vocabulary, yielding keyword lists that are often hard to interpret directly. LLM-driven approaches changed this: methods such as TopicGPT~\citep{pham2024topicgpt} and LiSA~\citep{liu2025llm} leverage LLMs to generate natural-language labels in an open semantic space, substantially improving interpretability. Yet this freedom introduces a systematic failure: LLM-generated labels are \textit{too broad}, semantically valid but unable to discriminate between neighboring clusters even when target clusters are highly specific. We formalize this phenomenon as \textbf{Topic Dilution}.

\begin{figure*}[t]
\centering
\includegraphics[width=\linewidth]{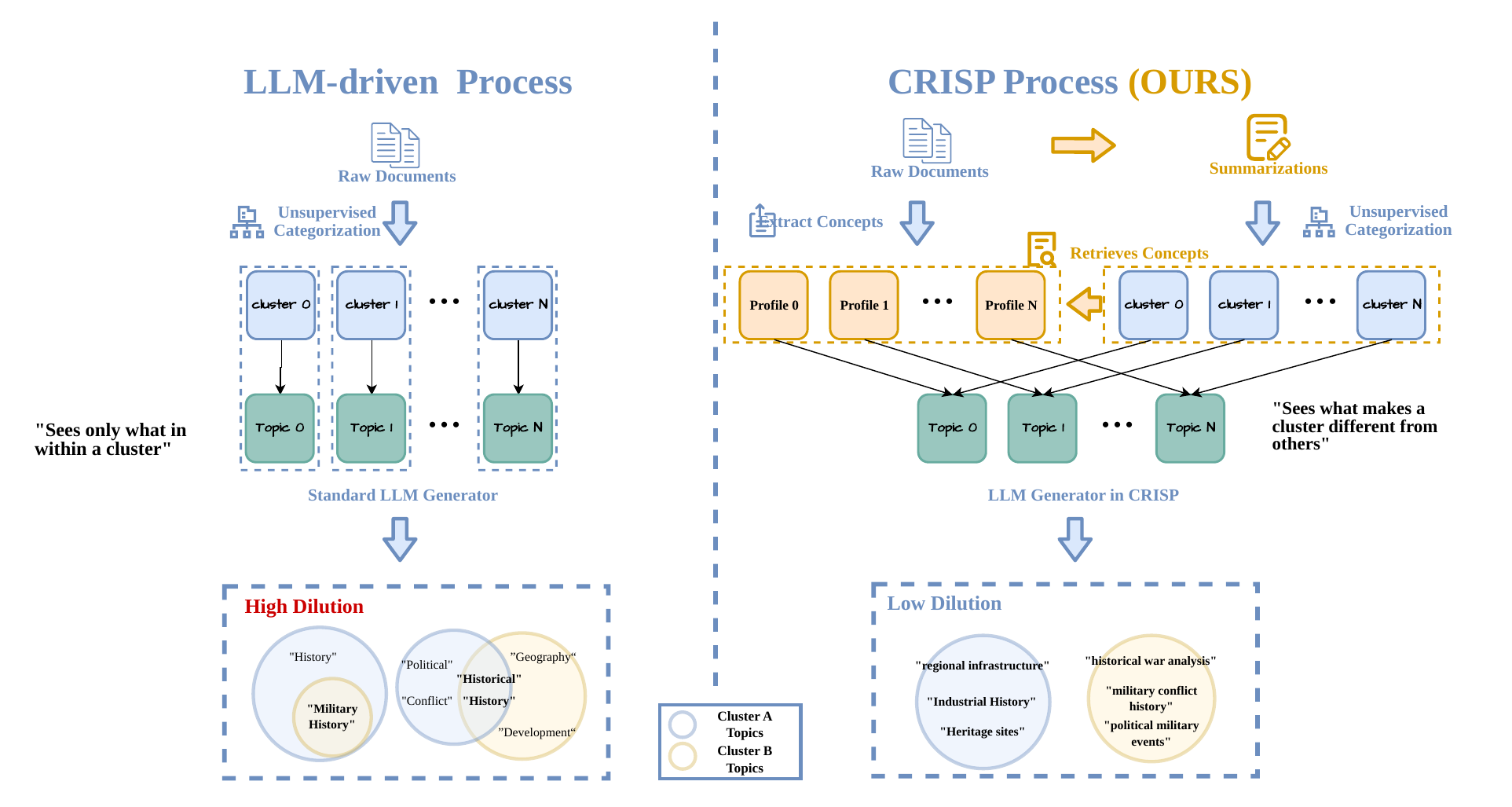}
\caption{\textbf{Paradigm comparison between standard cluster-wise independent labeling (left) and \crisp{} (right).}
Standard pipelines feed each cluster to the LLM in isolation, so the model ``sees only what is within a cluster'' and produces over-generalized, semantically overlapping labels (e.g., both adjacent clusters converge to \textit{History}-family terms). \crisp{} first extracts a global concept vocabulary from all documents and constructs per-cluster discriminative profiles (amber boxes) by scoring all concepts for discriminative utility via Jacobian-based ablation and retrieving the cluster-relevant top discriminators for each cluster. The LLM then generates labels conditioned on these cross-cluster contrastive signals, recovering cluster-specific, non-overlapping labels (e.g., \textit{regional infrastructure} vs.\ \textit{military conflict history}).}
\label{fig:paradigm_comparison}
\end{figure*}

The tendency of LLM-generated labels to be overly broad has been noted in prior work~\citep{liu2025llm,peters2025generalization}: labels such as \textit{Technology} emerge even when target clusters are far more specific, yet the phenomenon has remained an informal observation without quantitative characterization. LiSA attributes it to LLM instruction-following limitations and corrects it post-hoc via a trained Topic Prediction Network, addressing downstream symptoms rather than the upstream cause. Diluted labels are factually valid; unlike hallucinations, their failure is \textit{discriminative}. We trace the root cause to two interacting structural deficiencies: \textit{contextual isolation} (standard pipelines generate each cluster's label independently, depriving the LLM of cross-cluster contrastive signal essential for discrimination) and \textit{unfiltered intra-cluster noise} (the absence of frequency-based filtering allows background vocabulary to dilute cluster-specific signals). Topic dilution is therefore a \textit{structural inevitability} of the independent paradigm, not correctable through better prompting alone (Figure~\ref{fig:paradigm_comparison}).

We propose \crisp{}, a training-free \textit{Coarse-to-Fine} framework that addresses both deficiencies at the generation stage. Unlike the prevailing one-pass independent paradigm, \crisp{} first constructs a discriminative profile of the entire document space (\textit{Coarse stage}), then uses this profile to steer fine-grained label generation for each cluster (\textit{Fine stage}). Concretely, \crisp{} operates in three stages: \textit{Semantic Basis Induction} distills the corpus into atomic concepts as a unified vocabulary; \textit{Adaptive Global Profiling} constructs a compact discriminative profile per cluster, identifying specificity anchors and filtering shared background noise; \textit{Guided Fine-grained Generation} assembles these signals into structured constraints that steer the LLM toward distinctive labels. \crisp{} does not require fine-tuning and integrates with any LLM.
We conclude our contributions of this paper as follows: \\
\textbf{(i)}~We formalize Topic Dilution as a systematic pathology in LLM-based topic modeling, tracing its root cause to contextual isolation in the cluster-wise independent generation paradigm. \\
\textbf{(ii)}~We propose \crisp{}, a training-free Coarse-to-Fine framework that constructs global discriminative profiles to guide label generation, providing the LLM with cross-cluster awareness absent from cluster-wise generation. \\
\textbf{(iii)}~We introduce Semantic Entropy ($\hsem$), a metric designed for generative topic models that captures over-generalization where co-occurrence-based coherence measures fail. On three benchmarks, \crisp{} reduces $\hsem$ to within $0.01$ entropy units of embedding-based discriminability on all three benchmarks and improves label-driven retrieval P@5 from 0.37 to 0.71. On 20\,Newsgroups, \crisp{}-All achieves a zero-shot classification Macro-F1 of 44.3\,\%, compared with 33.8\,\% for TopicGPT.


\section{Related Work}
\label{sec:related_work}

\paragraph{Classical and embedding-based topic modeling.}
Latent Dirichlet Allocation~\citep{blei2003latent} represents topics as word
distributions, but yields keyword lists that are hard to
interpret~\citep{chang2009reading}, spurring extensive labeling work.
Embedding methods address this: BERTopic~\citep{grootendorst2022bertopic}
distills cluster statistics into topic representations, and
FASTopic~\citep{wu2024fastopic} leverages pretrained transformers for fast,
stable cross-domain inference; unified toolkits and surveys complement these
foundations~\citep{terragni2021octis,abdelrazek2023topic,qiang2020short}.
All operate under a closed-set vocabulary constraint, motivating LLM-based
approaches that generate topics in an open semantic
space~\citep{wu2024survey}.

\paragraph{LLM-driven topic modeling.}
Prompting-based methods apply LLMs to summarize and label
topics~\citep{wang2023prompting,pham2024topicgpt}; GPTopic~\citep{reuter2024gptopic}
adds iterative refinement via LLM feedback.
Despite improving interpretability, these methods exhibit a systematic bias toward high-level
concepts insufficient for fine-grained
analysis~\citep{holtzman2019curious,ouyang2022training}.
A parallel line integrates LLMs into the clustering loop to improve
coherence~\citep{viswanathan2024large,zhang2023clusterllm}, but all
remain single-pass: each cluster's label is generated without visibility
into neighboring clusters.
LiSA~\citep{liu2025llm} is most directly comparable to \crisp{}: it
combines prompt-based generation with LLM-guided document reassignment, and
explicitly observes that LLM-generated topics are ``too
coarse-grained'' (a finding corroborated by
\citet{mu2024addressing}), correcting this post-hoc via a trained Topic
Prediction Network.
\crisp{} diagnoses the same phenomenon as \textit{contextual isolation}, a
structural information deficit, and addresses it training-free.

\paragraph{Granularity and coherence control.}
The challenge of controlling topic granularity has attracted growing
attention~\citep{boyd2017applications}.
At the prompt level, \citet{mu2024alternative} establish granularity
evaluation protocols showing that careful prompting can guide topic
refinement; \citet{mu2024addressing} apply DPO fine-tuning of Mistral-7B
for granularity adherence; and \citet{moon2026industry} restrict the LLM's
semantic scope via pre-clustering.
Post-hoc, \citet{chang2025large} replace semantically inconsistent intruder
words; \citet{janssens2025llm} combine BERTopic with iterative LLM-guided
topic reduction; and LITA~\citep{chang2025lita} consolidates overlapping
topics during iterative generation~\citep{hoyle2022neural}.
Both strategies leave the root cause unaddressed: \textit{contextual
isolation} combined with \textit{intra-cluster noise} creates a structural
bias toward over-generalization.
\crisp{}'s training-free Coarse-to-Fine profiling provides cross-cluster
awareness before generation, constraining dilution at its source.

\section{Topic Dilution}
\label{sec:topic_dilution}

\subsection{Definition and Quantification}
\label{sec:definition}

We define \textit{Topic Dilution} as the systematic generation of labels that are semantically correct but excessively broad, failing to discriminate between neighboring clusters.  Unlike hallucinations, diluted labels are factually valid; their failure is \textit{discriminative}, not factual.  A label such as \textit{History} for a cluster about military conflicts during the First World War is not incorrect.  It simply erases the boundary that separates this cluster from a neighboring cluster about regional infrastructure or diplomatic negotiations---both receive identical \textit{History}-family labels under independent generation, despite covering fundamentally different content.

To quantify dilution, we introduce \textit{Semantic Entropy}.\footnote{This metric is
distinct from the homonymous \textit{Semantic Entropy} of~\citet{kuhn2023semantic}, which
quantifies epistemic uncertainty in LLM generation by measuring semantic equivalence
among sampled outputs. Our $\hsem$ measures distributional spread of a topic label
across cluster centroids (Eq.~\ref{eq:hsem}).}  Given a generated label $t$, we compute its embedding similarity to each cluster's centroid and normalize to obtain a conditional distribution $P(s_j \mid t)$ over the $k$ clusters:
\begin{equation}
H_{\text{sem}}(t) = -\sum_{j=1}^{k} P(s_j \mid t) \log P(s_j \mid t).
\label{eq:hsem}
\end{equation}
Low $H_{\text{sem}}$ means the label's semantic probability mass concentrates on one cluster; it is discriminative.  High $H_{\text{sem}}$ means the mass spreads across many clusters; the label is diluted.

\subsection{Causal Analysis}
\label{sec:causal_analysis}

Topic dilution is not an incidental failure but a structural consequence of the standard \textit{cluster-wise independent generation} paradigm.  We identify two interacting deficiencies.

\paragraph{Contextual isolation.} Ideal topic labeling would jointly optimize within-cluster fidelity and cross-cluster separability:
\begin{equation}
\mathcal{L}_{\text{global}}(t_i) = \mathcal{R}(t_i, C_i) - \lambda \sum_{j \neq i} \mathcal{O}(t_i, C_j),
\label{eq:global_loss}
\end{equation}
where $\mathcal{R}$ measures how faithfully $t_i$ represents $C_i$, and $\mathcal{O}$ penalizes semantic overlap with other clusters $C_j$.

Under cluster-wise independent generation, however, the LLM generates $t_i$ from documents of $C_i$ alone.  The cross-cluster penalty $\sum_{j \neq i} \mathcal{O}(t_i, C_j)$ is \textit{absent by construction}. The model never sees evidence that could inform discriminative labeling.  This is an information-level deficiency, not a prompt-design issue.

\paragraph{Unfiltered intra-cluster noise.}  Raw cluster documents contain background vocabulary and cross-domain terms irrelevant to the cluster's core theme.  Classical methods filter such noise through TF-IDF weighting~\citep{joachims1996probabilistic}; LLMs, processing raw text, lack an equivalent mechanism.  Formally, this corrupts the fidelity term $\mathcal{R}$ in Eq.~(\ref{eq:global_loss}): the LLM maximizes $\mathcal{R}(t_i, \tilde{C}_i)$ against a noisy surrogate $\tilde{C}_i = C_i \cup \mathcal{N}$---where $\mathcal{N}$ denotes background noise vocabulary---rather than the cluster's distinctive core $C_i$.  The result is a systematic bias toward labels broad enough to subsume both topical signal and noise.

\section{Methodology: \crisp{}}
\label{sec:methodology}

\begin{figure*}[t]
\centering
\includegraphics[width=0.9\linewidth]{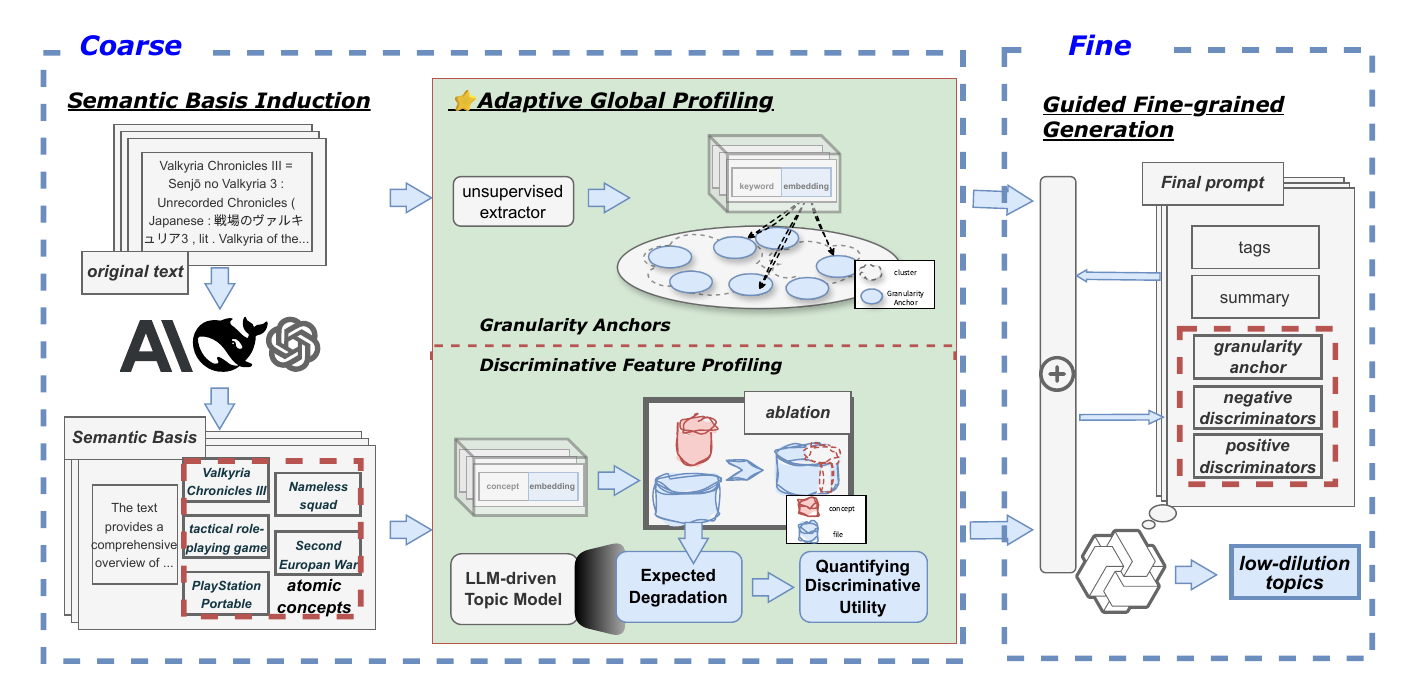}
\caption{Architecture of \crisp{}. The framework operates in three stages.
(1) Semantic Basis Induction---documents are distilled into structured records and pooled into a global concept vocabulary before embedding and clustering; (2) Adaptive Global Profiling---granularity anchors and Jacobian-based concept ablation identify discriminative concepts, forming positive and negative global pools encoded as semantic indexes; (3) Guided Fine-grained Generation---per-cluster constraint triples retrieved from the global pools are injected into structured LLM prompts to produce granularity-specific, discriminative topic labels.}
\label{fig:Crisp}
\vspace{-0.5em}
\end{figure*}

\crisp{} addresses both structural deficiencies identified in \S\ref{sec:topic_dilution} through three stages: \textit{Semantic Basis Induction}~(\S\ref{sec:basis_induction}), \textit{Adaptive Global Profiling}~(\S\ref{sec:global_profiling}), and \textit{Guided Fine-grained Generation}~(\S\ref{sec:guided_generation}).

\subsection{Semantic Basis Induction}
\label{sec:basis_induction}

Raw documents are semantically heterogeneous: each mixes core thematic content with
tangential references, domain idioms, and surface noise.
Semantic Basis Induction replaces this unstructured input with a clean, standardised
representation before any cluster-level analysis begins.

\paragraph{Document distillation.}
For each document $d \in \mathcal{D}$, an LLM extracts a structured record comprising:
a \textit{tag} (3--6-word phrase summarising the main topic),
\textit{atomic concepts} (3--6 specific keywords grounded \emph{verbatim} in the text,
with no synonyms or generalisations),
a \textit{description} (1--2-sentence paraphrase of core content),
and \textit{original quotes} (up to three verbatim sentences most representative of the
topic).
These fields are concatenated into a single \emph{combined} representation,
$\tilde{d} = [\text{tag};\;\text{description};\;\text{concepts};\;\text{quotes}]$,
which is the \emph{only} representation consumed by all downstream stages.
LLM-distilled text carries cleaner semantic signal than raw text: atomic concepts are
corpus-grounded and cannot be abstractive hypernyms; descriptions suppress tangential
content; the tag anchors the cluster-level theme.

\paragraph{Global concept vocabulary.}
The atomic concepts pooled across all distilled documents form the global concept
vocabulary $\mathcal{C}_{\text{global}} = \bigcup_{d \in \mathcal{D}} \mathrm{concepts}(\tilde{d})$.
LLM extraction is chosen here \emph{precisely for its semantic coherence}: these
concepts are embedding-ready semantic units that will later be scored for
discriminativity in the cluster geometry via the Jacobian-based ablation in Stage~2.
A purely extractive method would yield lexically-grounded but semantically fragmented
units that embed poorly and underperform in the ablation scoring.

\paragraph{From distillation to cluster geometry.}
The combined representations $\{\tilde{d}\}$ are embedded and partitioned into $k$
clusters via a standard reduction-and-clustering pipeline (e.g.,
UMAP~\citep{sainburg2021parametric}+HDBSCAN~\citep{mcinnes2017hdbscan} or
PCA+KMeans~\citep{mcqueen1967some}).
The specific algorithm is interchangeable; \crisp{} is backbone-agnostic.
What matters is that the reduction step defines a \emph{discriminative space}---the
geometric space in which cluster boundaries are instantiated---and all Stage~2
ablation computations are performed in \emph{this} space, not in the raw embedding
space.
The cluster assignments produced by this step, together with the distilled
representations and $\mathcal{C}_{\text{global}}$, are the inputs to Stage~2.

\subsection{Adaptive Global Profiling}
\label{sec:global_profiling}

With the distilled corpus $\{\tilde{d}\}$, the cluster assignments, and the concept
vocabulary $\mathcal{C}_{\text{global}}$ in hand, the Adaptive Global Profiling stage
quantifies each concept along two orthogonal dimensions, producing per-cluster
discriminative profiles that encode cross-cluster awareness in a form compact enough to
fit the LLM's context window.

\subsubsection{Granularity Anchors}

The first dimension counteracts over-generalisation.
Even given discriminative signals, an LLM may produce broad labels without a concrete
specificity target.
We supply this signal through extractive keywords drawn from the distilled
representations using KeyBERT with MMR diversity~\citep{grootendorst2020keybert}:
$\mathcal{G}_{\text{anchor}} = \bigcup_{d \in \mathcal{D}} K_{\tilde{d}}$,
where $K_{\tilde{d}}$ denotes the keywords extracted from $\tilde{d}$.

KeyBERT is chosen here for reasons opposite to those that motivate LLM extraction in
Stage~1.
$\mathcal{C}_{\text{global}}$ is produced by an LLM \emph{because} we need semantic
coherence for the ablation scoring.
$\mathcal{G}_{\text{anchor}}$, by contrast, is extracted by a corpus-frequency method
\emph{because} we explicitly \emph{do not} want semantic abstraction: the value of a
granularity anchor lies in its \emph{mechanical corpus-grounding}---it must appear
verbatim in the source text and thus cannot generalise beyond the literal vocabulary of
the cluster's documents.

\subsubsection{Discriminative Feature Profiling}
\label{sec:discriminative_profiling}

The second dimension targets contextual isolation: it identifies which concepts in
$\mathcal{C}_{\text{global}}$ distinguish each cluster from all others, providing the
cross-cluster signal that independent generation cannot supply.

\paragraph{Measuring discriminativity in the cluster's space.}
Discriminativity must be measured in the cluster's discriminative space---not the raw
embedding space---since a concept whose removal collapses a cluster boundary is a strong
discriminator regardless of its raw-embedding behaviour.
The mechanism is \textit{concept ablation}: for each $c \in \mathcal{C}_{\text{global}}$,
we remove $c$'s influence from the reduced-space document representations and observe
how cluster quality changes.
Naively subtracting $\eta c$ from the reduced point $\mathbf{z}$ ignores local manifold
geometry; we instead apply a first-order approximation that constrains the perturbation
to the local tangent space $T_{\mathbf{z}}\mathcal{M}$ defined by the Jacobian
$J_{\mathbf{z}}$ of the reduction function:
\begin{equation}
\mathbf{z}' = \mathbf{z} - \eta \cdot
              \frac{J_{\mathbf{z}} \cdot c}{\|J_{\mathbf{z}} \cdot c\|}.
\label{eq:ablation}
\end{equation}
For PCA-based reductions $J_{\mathbf{z}}$ is the projection matrix and the operator is
linear; for neural encoders such as Parametric UMAP it is obtained via autograd combined
with a Lazy Jacobian Projection strategy that keeps profiling tractable at scale.
Backend operators and the full algorithm are detailed in Appendix~\ref{app:jacobian}.

\paragraph{Discriminative utility score.}
Using the ablation operator $\mathcal{A}(\mathbf{z}, c)$ defined by
Eq.~(\ref{eq:ablation}), the discriminative utility of concept $c$ is:
\begin{equation}
\Delta(c) = \mathbb{E}_{\mathbf{z} \in \mathcal{D}}
            \bigl[S(\mathbf{z}) - S(\mathcal{A}(\mathbf{z}, c))\bigr],
\label{eq:delta}
\end{equation}
where $S(\cdot)$ is a cluster quality scorer adapted to the clustering backend:
a centroid-margin scorer for compact KMeans clusters, and an exemplar-probability
scorer for density-based HDBSCAN clusters that preserves non-convex topology.
A high $\Delta(c)$ indicates that removing $c$ significantly degrades cluster
boundaries; a low $\Delta(c)$ marks $c$ as background noise orthogonal to the cluster
topology.

\paragraph{Global discriminative pools and per-cluster retrieval.}
$\Delta(c)$ scores are computed for every $c \in \mathcal{C}_{\text{global}}$ across
the full corpus.
For each concept's \emph{source cluster}---the cluster whose documents the concept was
originally extracted from in Stage~1---we select the top and bottom $10\%$ by $\Delta$ to
form two global discriminative pools: $\mathcal{C}^{+}$, the union of the top-$10\%$
discriminators across all source clusters (concepts globally important for maintaining
cluster boundaries), and $\mathcal{C}^{-}$, the union of the bottom-$10\%$ (background
noise shared across the cluster topology).
Together with $\mathcal{G}_{\text{anchor}}$, these pools are encoded as dense semantic
indexes (Stage~2c, using FAISS flat inner-product indexes on normalised embeddings).
The per-cluster constraint components $\mathcal{C}^{+}_k$, $\mathcal{C}^{-}_k$, and
$\mathcal{G}_k$ are then obtained by \emph{semantic retrieval} in Stage~3: cluster
$k$'s distilled representative content serves as a query to retrieve the top-$K$ most
semantically aligned concepts from each pool.
This retrieval step adapts the global discriminative vocabulary to each cluster's
specific semantic signature---a concept originally sourced from a different cluster may
be retrieved for cluster $k$ if it best characterises what makes $k$ distinctive.

\subsection{Guided Fine-grained Generation}
\label{sec:guided_generation}

The Fine stage translates the global profile from Stages~1--2 into structured LLM
constraints.
For each cluster $S_k$, the semantic retrieval step described above yields a
\textit{constraint triple} $\{\mathcal{G}_k, \mathcal{C}^{+}_k, \mathcal{C}^{-}_k\}$
whose three components carry complementary roles:

\textit{Granularity Constraint}~$\mathcal{G}_k$: the subset of
$\mathcal{G}_{\text{anchor}}$ originating from documents in $S_k$.
These lexically-grounded terms establish a specificity lower bound, preventing the
label from drifting upward into broad category terms such as \textit{Technology} or
\textit{History}.

\textit{Boundary Constraint}~$\mathcal{C}^{+}_k$: the positive discriminators, injected
as mandatory semantic attractors.
They communicate to the LLM precisely what distinguishes $S_k$ from every other
cluster---the cross-cluster signal that contextual isolation denies.

\textit{Exclusion Constraint}~$\mathcal{C}^{-}_k$: the negative discriminators, marked
as low-priority background.
They prevent the LLM from anchoring generation on shared noise vocabulary that would
otherwise dilute the label into a broad cross-cluster term.

The constraint triple is assembled into a structured prompt that conditions the LLM:
\begin{equation}
\text{Topic}_k = \text{LLM}\!\left(
  \text{Prompt} \mid S_k,\;
  \{\mathcal{G}_k,\; \mathcal{C}^{+}_k,\; \mathcal{C}^{-}_k\}
\right).
\label{eq:generation}
\end{equation}
Constraints are presented as explicit structured fields rather than embedded in natural
language, maximising their salience in the LLM's attention.

\section{Experiments}
\label{sec:experiments}

We conduct comprehensive experiments to validate three capabilities of \crisp{}:
(i)~it mitigates topic dilution, achieving embedding-based-method-level semantic
discriminability with generative labels;
(ii)~label quality gains transfer to downstream retrieval and zero-shot classification;
and (iii)~each improvement is traceable to a specific component of the constraint triple.
Implementation details appear in Appendix~\ref{app:implementation}; supplementary
analyses---metric external validation, qualitative cluster disambiguation, and per-cluster
dilution diagnostics---appear in Appendix~\ref{sec:appendix}.

\subsection{Experimental Setup}
\label{sec:setup}

\textbf{Datasets.}\ We evaluate on three benchmarks of increasing semantic heterogeneity:
\textit{20\,Newsgroups}~\citep{lang1995newsweeder} (18{,}846 documents, 20 ground-truth
categories), \textit{US Congressional Bills}~\citep{hoyle2022neural} ($\sim$10{,}000
documents, hierarchical legislative topics), and
\textit{Wikipedia-20k}~\citep{merity2017regularizing} ($\sim$20{,}000 articles,
15 super-categories). 20\,Newsgroups provides aligned ground truth for classification
evaluation; the other two probe robustness under domain-specific and multi-granularity
structure.

\textbf{Baselines.}\ We compare \crisp{} against six methods spanning three paradigms.
\textit{Statistical}: LDA~\citep{blei2003latent} with $K\!=\!50$ (\textsc{Lda}-50) and
$K\!=\!20$ (\textsc{Lda}-20).
\textit{Embedding/neural}: BERTopic~\citep{grootendorst2022bertopic} and
CTM~\citep{bianchi2021pre}.
\textit{LLM-based}: LiSA~\citep{liu2025llm}, FASTopic~\citep{wu2024fastopic}, and
TopicGPT~\citep{pham2024topicgpt} (the strongest published prompting baseline using a
comparable backbone LLM).
\crisp{} uses UMAP~\citep{sainburg2021parametric}+HDBSCAN~\citep{mcinnes2017hdbscan} unless
stated otherwise.

\textbf{\crisp{} variants.}
Table~\ref{tab:classification} evaluates four constraint injection configurations.
\textit{\crisp{}-Standard} injects only the Granularity Constraint ($\mathcal{G}_k$).
\textit{\crisp{}-EC$^+$} injects only $\mathcal{C}^+_k$ (Boundary Constraint alone).
\textit{\crisp{}-EC$^-$} injects only $\mathcal{C}^-_k$ (Exclusion Constraint alone).
\textit{\crisp{}-All} injects the full constraint triple
($\mathcal{G}_k$, $\mathcal{C}^+_k$, $\mathcal{C}^-_k$).
\textit{\crisp{}-Base$^\dagger$} replaces LLM generation with KeyBERT extractive labels
and serves as a no-generation reference point (see Table~\ref{tab:classification}
footnote).

\textbf{Metrics.}
Standard topic quality metrics are split into two tiers based on their suitability for
generative methods.
Topic Coherence $C_V$~\citep{roeder2015exploring} and Topic Diversity
(TD)~\citep{dieng2020topic} assume topic labels are drawn from the corpus vocabulary and
systematically undervalue generative natural-language labels~\citep{hoyle2021automated}
(see Appendix~\ref{app:metric_rationale} for a detailed analysis).
We include them for comparability with prior work but treat them as secondary indicators.

\paragraph{Embedding-based metrics---primary evaluation.}
\textbf{Embedding Coherence} ($\cemb$)~\citep{fang2016using}: mean cosine similarity
between a topic label's embedding and its constituent terms; a diluted hypernym drifts
toward the entire vocabulary centroid.
\textbf{Semantic Diversity} ($D_{\text{sem}}$): mean pairwise $1\!-\!\cos$ distance
across all topic label embeddings; high values confirm labels occupy distinct embedding
regions.
Together, $\cemb$ and $D_{\text{sem}}$ directly capture the compactness--separation pair
that dilution erodes, without corpus co-occurrence dependence.

Additional metrics reported per experiment: $\hsem$ (Eq.~\ref{eq:hsem}), cluster quality
(Purity), retrieval (NDCG@$k$, P@$k$ under dense
Sentence-BERT~\citep{reimers2019sentence} and sparse BM25~\citep{robertson2009probabilistic}),
and classification (Accuracy, Macro-F1 after Hungarian alignment).

\textbf{Implementation.}\ All experiments use \texttt{all-MiniLM-L6-v2} embeddings and
DeepSeek-Chat~\citep{bi2024deepseek} as the LLM backbone; full details appear in
Appendix~\ref{app:implementation}.

\subsection{Topic Dilution Mitigation: \crisp{} Matches Embedding-Based Discriminability}
\label{sec:hsem_comparison}

Table~\ref{tab:dilution_metrics} demonstrates \crisp{}'s dilution-mitigation capability.
\crisp{} reduces $\hsem$ relative to TopicGPT across all three benchmarks
(e.g., $3.39\!\to\!2.88$ on 20\,Newsgroups), confirming that unconstrained LLM generation
suffers from severe semantic leakage. More strikingly, \crisp{} matches BERTopic---a native
embedding-clustering model whose topics are directly shaped by the geometric structure of
the document space---to within $0.01$ entropy units on every dataset. This is the core result of the paper:
by constructing a global discriminative profile before generation, \crisp{} achieves the
discriminative boundary precision of extraction-based methods while retaining full generative
expressiveness. No prior generative topic method has demonstrated this level of semantic
alignment with the underlying document topology.
External validation in Appendix~\ref{sec:appendix} confirms $\hsem$ as a reliable
discriminability predictor: Spearman $\rho\!=\!{+}0.745$ ($p\!=\!0.021$) between
$\hsem$ and downstream Macro-F1 across all eight evaluated methods.

\begin{table}[t]
\centering
\caption{Semantic Entropy ($\hsem$, $\downarrow$ lower is better) across three datasets.
\crisp{} virtually closes the discriminability gap between generative and
embedding-based methods, converging to within $0.01$ entropy units of BERTopic on every dataset.}
\label{tab:dilution_metrics}
\small
\setlength{\tabcolsep}{10pt}
\begin{tabular}{lccc}
\toprule
Dataset & BERTopic & TopicGPT & \crisp{} \\
\midrule
20\,Newsgroups & 2.88 & 3.39 & \textbf{2.88} \\
Bills          & 3.04 & 3.09 & \textbf{3.04} \\
Wikipedia      & 2.47 & 2.82 & \textbf{2.46} \\
\bottomrule
\vspace{-0.5em}
\end{tabular}
\end{table}

Embedding-coherence and diversity comparisons across six methods and three datasets appear in Appendix~\ref{app:general_quality}.

\subsection{Downstream I: Label-Driven Retrieval}
\label{sec:downstream_retrieval}

\textbf{Setup.}\ We simulate label-based document retrieval on Wikipedia-20k: each generated
topic label serves as a query and documents from the corresponding ground-truth category are
relevant. We report P@5 and NDCG@10 under both dense (Sentence-BERT) and sparse (BM25)
settings. To isolate the contribution of \crisp{}'s global profiling stage from the
underlying LLM capability, we introduce a \textbf{Base Kernel} baseline: a minimal LLM
prompt that summarizes each cluster using only its raw intra-cluster tags, without any
global discriminative injection ($\mathcal{G}_k$, $\mathcal{C}^{+}_k$,
$\mathcal{C}^{-}_k$). The Base Kernel represents the best achievable result with \crisp{}'s
clustering pipeline but without the discriminative profiling stage.

\begin{table}[t]
\centering
\caption{Label-driven document retrieval on Wikipedia-20k ($\uparrow$ higher is better).
Base Kernel = minimal LLM prompt without global profiling, isolating the contribution of
\crisp{}'s discriminative injection. TopicGPT's low scores reflect severe label
redundancy ($\hsem\!=\!2.82$).}
\label{tab:retrieval}
\small
\setlength{\tabcolsep}{7pt}
\begin{tabular}{lcccc}
\toprule
& \multicolumn{2}{c}{P@5} & \multicolumn{2}{c}{NDCG@10} \\
\cmidrule(lr){2-3}\cmidrule(lr){4-5}
Method      & Dense & Sparse & Dense & Sparse \\
\midrule
TopicGPT    & 0.37  & 0.31   & 0.22  & 0.22 \\
Base Kernel & 0.53  & 0.53   & 0.54  & 0.54 \\
\crisp{}    & \textbf{0.71} & \textbf{0.67} & \textbf{0.71} & \textbf{0.67} \\
\bottomrule
\end{tabular}
\end{table}

Table~\ref{tab:retrieval} establishes a direct link between label dilution and retrieval
utility. TopicGPT, which exhibits the highest $\hsem$ on Wikipedia ($2.82$), achieves
only P@5$\,{=}\,0.37$ and NDCG@10$\,{=}\,0.22$ under dense retrieval: diluted labels
generate ambiguous queries that retrieve topically adjacent but thematically incorrect
documents (Figure~\ref{fig:paradigm_comparison}).

The Base Kernel result decomposes the gain into two contributions. Switching from
TopicGPT's template-based generation to a clean cluster-summary prompt without global
profiling already raises NDCG@10 from $0.22$ to $0.54$ ($+145\%$), confirming that
\crisp{}'s clustering topology provides an independent retrieval advantage. The additional
$+0.17$ NDCG@10 gain from Base Kernel to \crisp{} ($0.54\!\to\!0.71$) is attributable
exclusively to the global discriminative profile, since only the label generation step
differs between the two. Gains are consistent across dense and sparse retrieval backends,
confirming that the improvement stems from label semantic quality rather than retrieval
paradigm artifacts.

\subsection{Downstream II: Zero-Shot Document Classification}
\label{sec:downstream_classification}

Retrieval probes query-document affinity. Classification probes label--label
\textit{discrimination}: when documents are assigned to their nearest topic label by cosine
similarity, diluted labels collapse multiple ground-truth categories under the same broad
name. We embed each label, assign each document to its argmax label in Sentence-BERT space,
and compute Macro-F1 after Hungarian alignment between predicted clusters and the 20 ground-truth
categories of 20\,Newsgroups (Table~\ref{tab:classification}).

\begin{table}[t]
\centering
\caption{Zero-shot document classification on 20\,Newsgroups (18{,}846 documents, 20
ground-truth categories). Macro-F1 computed after Hungarian alignment; see \S\ref{sec:downstream_classification} for protocol.}
\label{tab:classification}
\small
\setlength{\tabcolsep}{7pt}
\begin{tabular}{lcccc}
\toprule
Method & $K$ & Accuracy & Macro-F1 & Purity \\
\midrule
\multicolumn{5}{l}{\textit{Statistical}} \\
\textsc{Lda}-20           & 20 & \textbf{0.351} & 0.326 & 0.353 \\
\textsc{Lda}-50           & 50 & 0.338 & \textbf{0.522} & 0.400 \\
\midrule
\multicolumn{5}{l}{\textit{LLM-based, no global profile}} \\
TopicGPT                  & 29 & 0.326 & 0.338 & 0.323 \\
\midrule
\multicolumn{5}{l}{\textit{\crisp{} (Coarse-to-Fine framework)}} \\
\crisp{}-Base$^{\dagger}$ & 50 & 0.337 & 0.479 & \textbf{0.442} \\
\crisp{}-Standard         & 50 & 0.309 & 0.469 & 0.414 \\
\crisp{}-EC$^{+}$         & 50 & 0.327 & 0.466 & 0.422 \\
\crisp{}-EC$^{-}$         & 50 & 0.304 & 0.452 & 0.429 \\
\crisp{}-All              & 50 & 0.311 & 0.443 & 0.414 \\
\bottomrule
\end{tabular}
\\[0.4em]
\footnotesize $^{\dagger}$ KeyBERT extractive labels without LLM injection;
included as a no-LLM reference point.
\end{table}

Three findings characterize the results. First, all \crisp{} variants improve Macro-F1
over TopicGPT by $+10$ to $+14$ points and Purity by $+9$ to $+12$ points. The gain is
end-to-end: \crisp{}'s embedding-based clustering with $K\!=\!50$ fine-grained clusters
aligns more closely with the 20-class ground-truth structure than TopicGPT's $K\!=\!29$
coarser clusters.

Second, TopicGPT's low Macro-F1 traces to severe label redundancy. Its fixed template
(\textit{``X, X-related, X-discussion, X-analysis''}) produces label pairs such as
\textit{computer science}/\textit{computer software} (cosine similarity $0.83$) and
\textit{medicine}/\textit{healthcare} ($0.80$), causing classification collapse where
ground-truth categories sharing a broad vocabulary are merged at assignment time.
\crisp{}'s structural injection delivers labels that simultaneously distinguish documents
\textit{within} a category from those \textit{between} categories.

Third, \textsc{Lda}-50 and \crisp{}-Base$^\dagger$ achieve strong Macro-F1 through a
shared mechanism: extractive keyword labels have narrow, non-overlapping embedding cones
that produce clean argmax assignments.
\crisp{}-All's descriptive labels spread cosine similarity across semantically adjacent
labels at $K\!=\!50$ granularity---a task-specific trade-off where label benefits retrieval but costs cosine-argmax precision.
The LLM-generated \crisp{} variants obtain Macro-F1 scores of 44.3--46.9\,\%,
compared with 33.8\,\% for TopicGPT; \textsc{Lda}-50 achieves the highest score
overall (52.2\,\%).

\subsection{Ablation: Decomposing the Constraint Triple}
\label{sec:ablation}

We decompose \crisp{}'s constraint triple on Wikipedia-20k by activating one component at
a time, holding the clustering backbone and prompt scaffold fixed.
Table~\ref{tab:ablation_wiki} reports $\hsem$, $D_{\text{sem}}$, and $\cemb$, which
together characterize dilution mitigation, inter-topic separation, and intra-topic
compactness.

\begin{table}[t]
\centering
\caption{Per-constraint ablation on Wikipedia-20k. Each row activates only the indicated
constraint; \crisp{}-All combines the full triple. Boundary Constraint
($\mathcal{C}^{+}_k$) is the primary driver of $\hsem$ reduction; Granularity Constraint
($\mathcal{G}_k$) is the primary driver of $D_{\text{sem}}$ improvement; the full
combination is super-additive on $D_{\text{sem}}$.}
\label{tab:ablation_wiki}
\small
\setlength{\tabcolsep}{12pt}
\begin{tabular}{lccc}
\toprule
Configuration & $\hsem$ ($\downarrow$) & $D_{\text{sem}}$ ($\uparrow$) & $\cemb$ ($\uparrow$) \\
\midrule
\textsc{Base} (no injection)             & 2.70 & 0.44 & 0.42 \\
$+\,\mathcal{G}_k$ (granularity)         & 2.69 & \textbf{0.80} & 0.45 \\
$+\,\mathcal{C}^{+}_k$ (positive)        & \textbf{2.06} & 0.77 & 0.51 \\
$+\,\mathcal{C}^{-}_k$ (negative)        & 2.69 & 0.79 & 0.42 \\
\crisp{}-All (full triple)               & \textbf{2.06} & \textbf{0.84} & \textbf{0.55} \\
\bottomrule
\end{tabular}
\end{table}

Each component dominates a distinct dimension. \textbf{Granularity Constraint}
($\mathcal{G}_k$) drives inter-topic separation ($D_{\text{sem}}$: $0.44\!\to\!0.80$,
$+82\%$) but barely moves $\hsem$ ($2.70\!\to\!2.69$): lexical specificity alone cannot
resolve cross-topic semantic overlap. \textbf{Boundary Constraint} ($\mathcal{C}^{+}_k$)
is the sole driver of dilution mitigation ($\hsem$: $2.70\!\to\!\mathbf{2.06}$, $-24\%$;
$\cemb\!\to\!0.51$), directly confirming the causal diagnosis of \S\ref{sec:causal_analysis}:
cluster-discriminative features compensate for the cross-cluster penalty that contextual
isolation removes. \textbf{Exclusion Constraint} ($\mathcal{C}^{-}_k$) alone yields modest
gains, but the full triple is \textit{super-additive} on $D_{\text{sem}}$
($0.80\,/\,0.77\,/\,0.79$ individual maxima vs.\ $0.84$ joint) and achieves the best
$\cemb$ ($0.55$)---confirming the complementary roles anticipated in
\S\ref{sec:methodology}: $\mathcal{G}_k$ sets the specificity floor, $\mathcal{C}^{+}_k$
steers toward cluster-defining features, and $\mathcal{C}^{-}_k$ suppresses residual
cross-cluster bleed.

\section{Limitations and Discussion}
\label{sec:discussion}

\subsection{Efficiency and Scalability}
\label{sec:efficiency}

\crisp{}'s global profiling (Stages~1--2) is a one-time offline preprocessing step.
For PCA backends, Stage~2 ablation requires $O(NM)$ operations where $N$ is the number
of documents and $M = |\mathcal{C}_{\text{global}}|$ is the concept vocabulary size; for
Parametric UMAP backends, the Lazy Jacobian Projection strategy
(Appendix~\ref{app:jacobian}) avoids materialising the full $N \times d_{\mathrm{red}}
\times d_{\mathrm{emb}}$ tensor, reducing memory cost to $O(N d_{\mathrm{emb}} + NM)$.
Once the FAISS discriminative indexes are built, Stage~3 label generation adds only a
single FAISS nearest-neighbour lookup before the normal LLM call.
\crisp{} requires no LLM fine-tuning and leaves the generation backend unchanged.

\subsection{Limitations}
\label{sec:limitations}

\paragraph{Component dependencies.}
\crisp{}'s concept extraction and granularity anchoring rely on existing tools
(DeepSeek-Chat, KeyBERT, Sentence-BERT).
Label quality is therefore bounded by the quality of these upstream components: a
weaker concept extractor yields a less discriminative global vocabulary, and a weaker
sentence encoder may produce noisy FAISS retrievals.
The core discovery mechanism---Jacobian-based discriminative scoring and the
Coarse-to-Fine constraint assembly---is tool-agnostic and would benefit directly from
improved concept extractors or encoders without modification.

\paragraph{Computational overhead at scale.}
Jacobian computation scales with corpus size and concept vocabulary.
For web-scale corpora, approximate Jacobian methods, random-projection-based concept
compression, or incremental update strategies would be necessary extensions.

\paragraph{Language and LLM generalizability.}
All experiments use DeepSeek-Chat on English corpora.
Extending \crisp{} to other languages would require a compatible multilingual sentence
encoder and a target-language LLM.
However, cross-lingual semantic alignment quality varies across embedding models, and
the specificity of granularity anchors may degrade for morphologically rich languages
where verbatim extraction misses inflected forms.

\section{Conclusion}
\label{sec:conclusion}

We formalize Topic Dilution as a structural failure in cluster-wise LLM labeling 
and propose \crisp{}, a training-free Coarse-to-Fine framework to counteract 
both structural deficiencies.
Where existing methods generate each cluster's label in isolation, \crisp{} first builds a discriminative profile of the full corpus and injects it as structured constraints, restoring the cross-cluster contrast that cluster-wise generation systematically suppresses.
Experiments across multiple benchmarks show that \crisp{} reduces semantic entropy to within $0.01$ entropy units of embedding-based discriminability on all three benchmarks and lifts retrieval P@5 from 0.37 to 0.71. On 20\,Newsgroups, \crisp{}-All achieves a zero-shot classification Macro-F1 of 44.3\,\%, compared with 33.8\,\% for TopicGPT.
Beyond these gains, this work formalizes an anecdotally observed labeling failure into a measurable problem and establishes Coarse-to-Fine constraint injection as a general foundation for discriminative generative topic models.


\bibliographystyle{plainnat}
\bibliography{references}

\appendix
\section{Technical Appendices}
\label{sec:appendix}

This appendix contains metric selection rationale (\S\ref{app:metric_rationale}),
implementation details (\S\ref{app:implementation}),
the Jacobian computation algorithm and ablation operator specifications
(\S\ref{app:jacobian}), supplementary studies that support but do not constitute
the headline claims of \S\ref{sec:experiments}: general topic quality across six methods
(\S\ref{app:general_quality}), validation of $\hsem$ as a predictor
of downstream discriminability (\S\ref{app:hsem_validation}), a qualitative
cluster-level case study (\S\ref{app:qualitative}), per-cluster proxy representation
diagnostics on Wikipedia (\S\ref{app:proxy_representation}), and robustness across
clustering backends (\S\ref{app:robustness}), and all LLM prompt templates used in
the pipeline (\S\ref{app:prompts}).

\subsection{Why Traditional Metrics Are Secondary for Generative Topic Models}
\label{app:metric_rationale}

Topic Coherence $C_V$~\citep{roeder2015exploring} and Topic Diversity
(TD)~\citep{dieng2020topic} are designed for closed-vocabulary models: $C_V$ measures
word co-occurrence consistency within topics, and TD counts the fraction of unique words
across topics.  Both assume topic labels are drawn from corpus vocabulary.  Generative
labels such as \textit{Military Conflict History} rarely appear verbatim in the corpus,
yielding near-zero co-occurrence scores despite genuine semantic precision---a systematic
blind spot documented in~\citet{hoyle2021automated}.  Likewise, TD measures only lexical
non-redundancy, not whether topics occupy distinct regions in semantic space: two topics
labeled \textit{``Computer Science Research''} and \textit{``Scientific Computing Methods''}
share no words (TD$\,{=}\,1$) yet are semantically near-identical.  These failure modes
explain why $C_V$ is low for all generative methods (LiSA, FASTopic, \crisp{}) in
Table~\ref{tab:general_quality}, and why downstream results in
\S\ref{sec:downstream_retrieval}--\ref{sec:downstream_classification} confirm $C_V$ is an
unreliable proxy for quality in this setting.

\subsection{General Topic Quality: \crisp{} Leads on Embedding Metrics}
\label{app:general_quality}

Table~\ref{tab:general_quality} presents a six-method comparison across three datasets and
four quality dimensions. Three patterns emerge consistently.

\textbf{Embedding coherence and semantic diversity.}
\crisp{} achieves the highest $\cemb$ across all three benchmarks and leads on
$D_{\text{sem}}$ on 20\,Newsgroups and Wikipedia, outperforming the nearest competitor
by up to $+0.16$ on $\cemb$ (20\,Newsgroups: $0.59$ vs.\ BERTopic $0.43$) and up to
$+0.22$ on $D_{\text{sem}}$ (20\,Newsgroups: $0.76$ vs.\ FASTopic $0.54$). On Bills,
BERTopic's densely-packed legislative clusters yield the highest $D_{\text{sem}}$
($0.64$); \crisp{} nonetheless leads on $\cemb$ ($0.44$ vs.\ CTM $0.40$), confirming
that constraint injection improves label compactness even when cluster geometry already
provides inter-label separation.

\textbf{Topic Diversity.}
\crisp{} achieves perfect TD ($1.00$) on all three datasets, as does FASTopic on
20\,Newsgroups and Wikipedia. Statistical models (LDA, CTM) and BERTopic recycle
high-frequency terms across topics, reflecting their dependence on shared corpus vocabulary.

\textbf{Coherence ($C_V$).}
\crisp{}'s $C_V$ is among the lowest across all datasets, as is LiSA's and FASTopic's---the
expected pattern for generative methods whose labels rarely appear verbatim in the corpus
(Appendix~\ref{app:metric_rationale}). Downstream results confirm $C_V$ is an unreliable
proxy for quality here (\S\ref{sec:downstream_retrieval}--\ref{sec:downstream_classification}).

\begin{table*}[h]
\centering
\caption{General topic quality across six methods and three datasets ($\uparrow$ higher
is better for all metrics). LiSA values for $\cemb$ and $D_{\text{sem}}$ were not reported
in the original publication (---). \crisp{} leads on $\cemb$ across all benchmarks and on $D_{\text{sem}}$ for 20\,Newsgroups
and Wikipedia; BERTopic leads on $D_{\text{sem}}$ for Bills. $C_V$ is depressed for all
generative methods by the systematic co-occurrence bias against natural-language labels
(\S\ref{sec:setup}).}
\label{tab:general_quality}
\small
\setlength{\tabcolsep}{4.5pt}
\begin{tabular}{lcccc|cccc|cccc}
\toprule
& \multicolumn{4}{c|}{20\,Newsgroups}
& \multicolumn{4}{c|}{Bills}
& \multicolumn{4}{c}{Wikipedia} \\
\cmidrule(lr){2-5}\cmidrule(lr){6-9}\cmidrule(lr){10-13}
Method
  & $C_V$ & TD & $\cemb$ & $D_{\text{sem}}$
  & $C_V$ & TD & $\cemb$ & $D_{\text{sem}}$
  & $C_V$ & TD & $\cemb$ & $D_{\text{sem}}$ \\
\midrule
LDA
  & \textbf{0.70} & 0.80 & 0.38 & 0.46
  & 0.59 & 0.72 & 0.37 & 0.36
  & 0.67 & 0.90 & 0.42 & 0.41 \\
BERTopic
  & 0.40 & 0.65 & 0.43 & 0.46
  & 0.45 & 0.46 & 0.36 & \textbf{0.64}
  & 0.37 & 0.31 & 0.42 & 0.44 \\
CTM
  & 0.62 & 0.84 & 0.34 & 0.47
  & 0.65 & 0.83 & 0.40 & 0.45
  & 0.71 & 0.99 & 0.39 & 0.43 \\
LiSA
  & ---  & ---  & ---  & ---
  & \textbf{0.70} & 0.96 & --- & ---
  & \textbf{0.79} & 0.97 & --- & --- \\
FASTopic
  & 0.53 & \textbf{1.00} & 0.34 & 0.54
  & 0.55 & 0.66 & 0.34 & 0.32
  & 0.73 & \textbf{1.00} & 0.40 & 0.53 \\
\crisp{} (Ours)
  & 0.49 & \textbf{1.00} & \textbf{0.59} & \textbf{0.76}
  & 0.44 & \textbf{1.00} & \textbf{0.44} & 0.57
  & 0.53 & \textbf{1.00} & \textbf{0.51} & \textbf{0.73} \\
\bottomrule
\end{tabular}
\end{table*}

\subsection{Semantic Entropy Predicts Downstream Discriminability}
\label{app:hsem_validation}

A natural concern is whether $\hsem$ is a reliable indicator of dilution or merely an
internal-consistency check for our own method. We test this with an
external-validation protocol: we compute $\hsem^{\ell}$, a label-similarity entropy variant
that scores inter-label distinctiveness (each label's similarity distribution to all other
labels, normalized to a probability distribution and entropized), and rank-correlate it with
the Macro-F1 of zero-shot classification on 20\,Newsgroups across all eight methods in
Table~\ref{tab:classification}. The Spearman correlation is $\rho = +0.745$ ($p = 0.021$,
$n=8$): methods with more distinct labels (higher $\hsem^{\ell}$) systematically achieve
higher classification Macro-F1.

\begin{table}[h]
\centering
\caption{Rank correlations between label-quality measures and downstream Macro-F1
on 20\,Newsgroups, computed across the eight methods in Table~\ref{tab:classification}.
$\hsem^{\ell}$ is the only label-quality measure that significantly predicts downstream
discriminability.}
\label{tab:hsem_correlation}
\small
\begin{tabular}{lcc}
\toprule
Predictor & Spearman $\rho$ vs.\ Macro-F1 & $p$-value \\
\midrule
$\hsem^{\ell}$ (label-similarity entropy) & $+0.745$ & $\mathbf{0.021}$ \\
Maximum inter-label cosine similarity     & $+0.050$ & $0.898$ \\
\bottomrule
\end{tabular}
\end{table}

By contrast, raw maximum inter-label similarity correlates negligibly with Macro-F1
($\rho = +0.05$, $p = 0.90$), confirming that the entropy formulation captures a
finer-grained property than a single-pair maximum. This correlation provides external
validation: $\hsem$ is not a re-statement of \crisp{}'s objective, but a metric whose
ranking of methods aligns with downstream task behavior across paradigms (statistical,
LLM-based, training-free).

\subsection{Qualitative Case Study: Inter-Cluster Label Disambiguation}
\label{app:qualitative}

To make the dilution--discrimination axis concrete, we examine three Wikipedia clusters
that fall in adjacent semantic neighborhoods under identical clustering: cluster~\#27
(\textit{graphics algorithms}), cluster~\#39 (\textit{cryptography policy}), and
cluster~\#38 (\textit{aerospace control}). Under \textsc{Base}'s KeyBERT labeling, the average
pairwise cosine similarity between the three clusters' labels is $0.630$; under \crisp{}-All
it falls to $0.170$, a $3.7\times$ reduction (Table~\ref{tab:qualitative}). The starkest pair
is \#27 vs.\,\#39: \textsc{Base} yields a similarity of $0.601$, while \crisp{} drops it to
$0.063$ by replacing shared generic terms with cluster-specific anchors and discriminators.

\begin{table}[h]
\centering
\caption{Inter-cluster label cosine similarity for three adjacent Wikipedia clusters under
identical UMAP+KMeans clustering. \textsc{Base} uses raw KeyBERT labels; \crisp{}-All uses
the full constraint triple. Lower is better (less semantic overlap).}
\label{tab:qualitative}
\small
\setlength{\tabcolsep}{6pt}
\begin{tabular}{lcc}
\toprule
Cluster pair & \textsc{Base} & \crisp{}-All \\
\midrule
\#27 (graphics) vs.\ \#39 (cryptography) & 0.601 & \textbf{0.063} \\
\#27 (graphics) vs.\ \#38 (aerospace)    & 0.529 & \textbf{0.330} \\
\#39 (cryptography) vs.\ \#38 (aerospace) & 0.762 & \textbf{0.119} \\
\midrule
Mean & 0.630 & \textbf{0.170} \\
\bottomrule
\end{tabular}
\end{table}

\subsection{Per-Cluster Proxy Representation: Where Dilution Concentrates}
\label{app:proxy_representation}

We further examine the proxy representation distance $D_{t,s}$, defined as the negative
cosine distance between a topic label embedding and its assigned cluster's documents
($D_{t,s}\!\in\!(-1, 0]$, larger = more representative; smaller = more diluted). Across
Wikipedia's 15 predicted clusters, mean $D_{t,s}$ ranges from $-0.101$ (\textit{Exoplanet,
Astronomy}) to $-0.479$ (\textit{Highways, Routes}). At the ground-truth-category level
(Table~\ref{tab:dts_by_category}), dilution is heaviest on narrow technical domains and
lightest on broad multi-disciplinary categories.

\begin{table}[h]
\centering
\caption{Proxy representation distance $D_{t,s}$ on Wikipedia, by ground-truth category
(top-5 lightest and top-5 heaviest dilution shown). Less negative values indicate the
generated label is closer in embedding space to the documents it nominally represents.}
\label{tab:dts_by_category}
\small
\setlength{\tabcolsep}{8pt}
\begin{tabular}{lcccc}
\toprule
Category & $|C|$ & mean $D_{t,s}$ & std $D_{t,s}$ & Dilution \\
\midrule
\multicolumn{5}{l}{\textit{Lightest dilution (broad multi-disciplinary categories)}} \\
Culture, sociology, and psychology & 254 & $-0.212$ & 0.083 & light \\
World history                       & 936 & $-0.218$ & 0.089 & light \\
Computing and engineering           & 220 & $-0.230$ & 0.067 & light \\
Economics and business              & 205 & $-0.256$ & 0.084 & light \\
Politics and government             & 403 & $-0.263$ & 0.090 & light \\
\midrule
\multicolumn{5}{l}{\textit{Heaviest dilution (narrow technical / domain-specific categories)}} \\
Warships and naval units & 1{,}058 & $-0.489$ & 0.060 & heavy \\
Pro wrestling            & 220     & $-0.512$ & 0.095 & heavy \\
Earth science            & 982     & $-0.527$ & 0.128 & heavy \\
Hockey                   & 192     & $-0.546$ & 0.095 & heavy \\
Classical compositions   & 69      & $-0.554$ & 0.142 & heavy \\
\bottomrule
\end{tabular}
\end{table}

This inverse relationship---narrower categories incurring more dilution---matches the
prediction of \S\ref{sec:causal_analysis}: contextual isolation hurts most when the desired
label is a precise discriminator that the LLM cannot derive from local content alone.
\textit{Hockey} or \textit{Classical compositions} cannot be distinguished from neighboring
sports or music categories without cross-cluster context, exactly the deficit \crisp{}
addresses.

\subsection{Robustness Across Clustering Backends}
\label{app:robustness}

A key design principle of \crisp{} is backbone agnosticism: the discriminative profiling
stage adapts its ablation operator to the geometry of whichever reduction and clustering
algorithm is in use (\S\ref{sec:methodology}). Table~\ref{tab:robustness_backends} tests
this claim on Wikipedia-20k by pairing two dimensionality reduction methods (PCA,
UMAP~\citep{sainburg2021parametric}) with two clustering algorithms
(K-Means~\citep{mcqueen1967some}, HDBSCAN~\citep{mcinnes2017hdbscan}).

\begin{table}[h]
\centering
\caption{Robustness of \crisp{} across four backend configurations on Wikipedia-20k.
For each configuration, \textsc{Base} = raw LLM naming, \crisp{} = full constraint
injection. \crisp{} improves $D_{\text{sem}}$ and $\cemb$ consistently regardless
of the underlying clustering algorithm or dimensionality reduction method.}
\label{tab:robustness_backends}
\small
\setlength{\tabcolsep}{4pt}
\begin{tabular}{lcccccc}
\toprule
\multirow{2}{*}{Configuration}
  & \multicolumn{2}{c}{$\hsem$ ($\downarrow$)}
  & \multicolumn{2}{c}{$D_{\text{sem}}$ ($\uparrow$)}
  & \multicolumn{2}{c}{$\cemb$ ($\uparrow$)} \\
\cmidrule(lr){2-3}\cmidrule(lr){4-5}\cmidrule(lr){6-7}
  & Base & \crisp{} & Base & \crisp{} & Base & \crisp{} \\
\midrule
PCA + KMeans   & 2.70 & 2.69 & 0.44 & \textbf{0.80} & 0.41 & \textbf{0.58} \\
PCA + HDBSCAN  & 2.07 & \textbf{2.06} & 0.44 & \textbf{0.85} & 0.41 & 0.55 \\
UMAP + KMeans  & 2.70 & 2.69 & 0.42 & 0.79 & 0.41 & 0.53 \\
UMAP + HDBSCAN & 2.48 & 2.47 & 0.44 & 0.81 & 0.42 & 0.56 \\
\bottomrule
\end{tabular}
\end{table}

Across all four backends, \crisp{} improves $D_{\text{sem}}$ by $+0.35$--$+0.41$
(from $\approx\!0.42$--$0.44$ to $0.79$--$0.85$) and $\cemb$ by $+0.12$--$+0.17$,
using linear subspace ablation (PCA path) and Jacobian-based manifold approximation
(UMAP path) respectively. The $\hsem$ reduction is modest for KMeans-based backends
($\approx\!-0.01$) because cluster boundaries under KMeans are more isotropic, offering
less discriminative signal for the positive feature selection step; HDBSCAN backends,
whose irregular cluster geometries produce sharper discriminative contrasts, benefit more.
Cluster quality (Purity, NMI, ARI) is identical between \textsc{Base} and \crisp{}
within each row by construction: Stage~3 modifies only label text, not document assignments.

\subsection{Implementation Details}
\label{app:implementation}

\textbf{Embeddings.} All document, concept, and label embeddings are computed with
\texttt{all-MiniLM-L6-v2}~\citep{reimers2019sentence}, a 384-dimensional sentence encoder
that provides a compact yet semantically rich representation space.

\textbf{LLM backbone.} DeepSeek-Chat~\citep{bi2024deepseek} serves as the LLM for both raw
topic naming (baseline \textsc{Base}) and Stage~3 guided generation. All calls use greedy
decoding (temperature $= 0$) for reproducibility.

\textbf{Concept ablation.} The ablation operator (Eq.~\ref{eq:ablation}) is applied in the
dimensionality-reduced space exposed by the clustering backend. We set $\eta\!=\!1$ with
tangent-space normalization for UMAP backends and direct projection subtraction for PCA
backends. Positive and negative concept sets $\mathcal{C}^{+}_k$ and $\mathcal{C}^{-}_k$
are formed by retaining the top and bottom $10\%$ of concepts ranked by discriminative
score, respectively.

\textbf{Clustering configurations.} Unless otherwise noted, all main-body experiments use
UMAP~\citep{sainburg2021parametric} dimensionality reduction to 5 dimensions followed by
HDBSCAN~\citep{mcinnes2017hdbscan}. For 20\,Newsgroups and the Congressional Bills
corpus, HDBSCAN parameters are tuned to match the ground-truth number of categories; for
Wikipedia-20k, $k\!=\!15$ following prior work.

\textbf{Retrieval evaluation.} Dense retrieval uses Sentence-BERT
(\texttt{all-MiniLM-L6-v2}) to encode both query labels and documents; sparse retrieval
uses BM25~\citep{robertson2009probabilistic} with default parameters. Metrics (P@5,
NDCG@10) are averaged over all 15 Wikipedia cluster labels used as queries.

\textbf{Classification evaluation.} Zero-shot classification on 20\,Newsgroups assigns each
test document to the cluster whose label embedding is nearest (cosine similarity). Predicted
labels are matched to ground-truth categories via the Hungarian
algorithm~\citep{amigo2009comparison} before computing Accuracy and Macro-F1.

\subsection{Jacobian Computation and Ablation Operators}
\label{app:jacobian}

This appendix details the two backend-specific ablation operators used in the
Discriminative Feature Profiling stage (\S\ref{sec:discriminative_profiling}) and the
Lazy Jacobian Projection strategy that makes the nonlinear operator computationally
feasible.

\subsubsection{Linear Ablation (PCA Path)}

For linear reduction spaces such as PCA, the Jacobian $J_{\mathbf{z}}$ is constant and
equal to the projection matrix $W \in \mathbb{R}^{k \times d}$.
Equation~(\ref{eq:ablation}) therefore reduces to:
\[
  \mathbf{z}'(x, c) = \mathbf{z}_{\mathrm{proj}}(x)
                      - (\mathbf{x} \cdot c)\;\mathbf{z}_{\mathrm{proj}}(c),
\]
where $\mathbf{z}_{\mathrm{proj}}(x) = (x - \mu)W^{\top}$ is the standard PCA
projection and $(x \cdot c)$ measures the presence of concept $c$ in document $x$.
All quantities can be pre-computed via batch matrix multiplication, giving an
$O(NM)$ ablation pass with no autograd overhead.

\subsubsection{Nonlinear Ablation (Parametric UMAP Path)}

For neural encoders such as Parametric UMAP~\citep{sainburg2021parametric}, the
Jacobian $J_{\mathbf{z}} = \partial \mathcal{E}_\phi / \partial \mathbf{z}$ varies
per sample and must be computed via autograd.
A first-order Taylor expansion around $\mathbf{z}$ gives:
\[
  \mathcal{E}_\phi(\mathbf{z} - \Delta\mathbf{z})
  \approx \mathcal{E}_\phi(\mathbf{z}) - J_{\mathbf{z}} \cdot \Delta\mathbf{z},
\]
and the ablated representation follows Eq.~(\ref{eq:ablation}) with
$J_{\mathbf{z}}$ computed at each sample point.

\paragraph{Lazy Jacobian Projection.}
Materialising the full Jacobian tensor
$J \in \mathbb{R}^{N \times d_{\mathrm{red}} \times d_{\mathrm{emb}}}$
is infeasible for realistic corpus sizes (e.g., $20{,}000 \times 5 \times 384$
requires $\sim$150\,M floats per batch).
Instead, we exploit the fact that downstream scoring only requires the projected
Jacobian-vector products $J_{\mathbf{z}} \cdot c$ for each concept $c$.
We compute these products \emph{dimension-by-dimension}: for each output dimension
$i \in \{1, \ldots, d_{\mathrm{red}}\}$, a single backward pass yields the gradient
$g_i = \partial z_i / \partial \mathbf{z} \in \mathbb{R}^{d_{\mathrm{emb}}}$;
the slice $[J_{\mathbf{z}} \cdot V]_{:,i}$ is then recovered as $G_i V^{\top}$ via a
batch matrix multiply, where $V \in \mathbb{R}^{M \times d_{\mathrm{emb}}}$ is the
concept embedding matrix.
This reduces peak memory from $O(N d_{\mathrm{red}} d_{\mathrm{emb}})$ to
$O(N d_{\mathrm{emb}} + NM)$, enabling GPU-accelerated profiling over tens of thousands
of documents without out-of-memory failures.
Results are accumulated on CPU and loaded to GPU in batches of 128 concepts during the
$\Delta(c)$ scoring pass.

\subsubsection{Cluster Quality Scorers}

The scoring function $S(\cdot)$ in Eq.~(\ref{eq:delta}) is selected based on the
clustering algorithm:

\textit{Centroid-Margin Scorer (KMeans).}
$S(\mathbf{z}) = \bar{d}_{\mathrm{other}}(\mathbf{z}) - d_{\mathrm{own}}(\mathbf{z}),$
where $d_{\mathrm{own}}$ is the cosine distance to the document's own cluster centroid
and $\bar{d}_{\mathrm{other}}$ is the mean cosine distance to all other centroids.
Positive margins indicate well-separated samples.

\textit{Exemplar-Probability Scorer (HDBSCAN).}
$S(\mathbf{z}) = \mathrm{softmax}(-d_{\mathrm{exemplar}})[\text{own cluster}],$
where $d_{\mathrm{exemplar}}$ is the distance to the closest exemplar of each cluster
(extracted from HDBSCAN's \texttt{prediction\_data}).
This preserves the non-convex topology that centroid distance would distort.

\subsection{Prompt Templates}
\label{app:prompts}

All LLM calls in \crisp{} use DeepSeek-Chat with temperature $0$ for reproducibility.
Template variables are typeset as \texttt{\{variable\}}.

\subsubsection{Stage 1: Semantic Basis Induction}

\noindent\textbf{System prompt:}
\begin{quote}\small
You are a precise information extractor.
Given a document, extract structured information in valid JSON.
\end{quote}

\noindent\textbf{User template:}
\begin{quote}\small
Extract the following from the document below and return ONLY valid JSON with these keys:\\
\texttt{"tag"}: a short phrase (3--6 words) summarising the main topic;\\
\texttt{"description"}: 1--2 sentences paraphrasing the document's core content;\\
\texttt{"atomic\_concepts"}: a JSON array of 3--6 atomic, specific keywords literally
grounded in the text (no synonyms, no generalisations);\\
\texttt{"original\_quotes"}: a JSON array of up to 3 verbatim sentences copied from
the text that best capture the topic.

\smallskip
Document: \texttt{\{text\}}

\smallskip
Return ONLY the JSON object, no markdown fences, no extra text.
\end{quote}

\subsubsection{Base Model Prompt (Baseline Raw Topic Naming)}
\label{app:prompt_base}

The \textsc{Base} baseline uses a single-pass cluster-wise prompt with no cross-cluster
context, establishing the independent labeling paradigm that \crisp{} corrects.

\noindent\textbf{System prompt:} \textit{You are a helpful assistant.}

\noindent\textbf{User template:}
\begin{quote}\small
Below are text samples from a single document cluster.\\
Your task: identify the \texttt{\{k\}} most representative topic keywords for this cluster.

\smallskip
Samples: \texttt{\{samples\}}

\smallskip
Output ONLY a JSON array of exactly \texttt{\{k\}} short keyword phrases (2--4 words each).\\
Example: \texttt{["keyword one", "keyword two", "keyword three"]}\\
No explanation, no markdown, only the JSON array.
\end{quote}

\subsubsection{Stage 3: Guided Label Generation}
\label{app:prompt_stage3}

All Stage~3 variants share the system prompt \textit{``You are a helpful assistant''}
and produce a semicolon-separated list of $k{=}5$ labels per cluster.
Variants differ only in which discriminative signals from Stage~2 are injected.
Table~\ref{tab:prompt_inputs} summarises the signal set of each ablation variant.

\begin{table}[h]
\centering\small
\caption{Discriminative signals injected per Stage~3 variant.
$\mathcal{G}_k$: granularity anchors (retrieved concepts at the cluster's abstraction
level); $\mathcal{C}^{+}_k$: high-discriminative concepts; $\mathcal{C}^{-}_k$:
low-discriminative (shared-background) concepts.}
\label{tab:prompt_inputs}
\begin{tabular}{lccc}
\toprule
Variant & $\mathcal{G}_k$ & $\mathcal{C}^{+}_k$ & $\mathcal{C}^{-}_k$ \\
\midrule
\crisp{}-Standard & $\checkmark$ & & \\
\crisp{}-EC$^{+}$ & & $\checkmark$ & \\
\crisp{}-EC$^{-}$ & & & $\checkmark$ \\
\crisp{}-All (Full) & $\checkmark$ & $\checkmark$ & $\checkmark$ \\
\bottomrule
\end{tabular}
\end{table}

\paragraph{Standard mode (\texttt{standard}).}
Injects $\mathcal{G}_k$ as \textit{Granularity Reference} to anchor abstraction level.
Inputs: \texttt{\{existing\_topic\}}, \texttt{\{retrieved\_terms\}} ($=\mathcal{G}_k$),
\texttt{\{cluster\_summary\}}.
Core instruction: ``Ensure the abstraction level aligns with the Granularity Reference.''

\paragraph{EC$^{+}$ mode (\texttt{ec\_top}).}
Injects $\mathcal{C}^{+}_k$ as \textit{Core Concepts with Mandatory Coverage}.
Inputs: \texttt{\{existing\_topic\}}, \texttt{\{retrieved\_terms\}} ($=\mathcal{C}^{+}_k$),
\texttt{\{cluster\_summary\}}.
Core instruction: ``Each label must semantically cover ALL core concepts; find the
appropriate abstraction level without over-generalization.''

\paragraph{EC$^{-}$ mode (\texttt{ec\_low}).}
Injects $\mathcal{C}^{-}_k$ as a \textit{Granularity Reference} that may contain
noisy terms.
Inputs: \texttt{\{existing\_topic\}}, \texttt{\{retrieved\_terms\}} ($=\mathcal{C}^{-}_k$),
\texttt{\{cluster\_summary\}}.
Core instruction: ``Ignore terms that do not contribute meaningful semantic value.''

\paragraph{Combined mode (\texttt{combined} / \texttt{all} --- full \crisp{}).}
Injects all three signal tiers with explicit priority ordering.\\
Inputs: \texttt{\{existing\_topic\}},
\texttt{\{high\_terms\}} ($=\mathcal{C}^{+}_k$, high priority),
\texttt{\{standard\_terms\}} ($=\mathcal{G}_k$, medium priority),
\texttt{\{low\_terms\}} ($=\mathcal{C}^{-}_k$, low priority),
\texttt{\{cluster\_summary\}}.\\
Core instructions: (1)~Capture the logical intersection of Core Concepts;
(2)~align abstraction level with Granularity Reference;
(3)~use Contextual Background only for disambiguation.

\end{document}